%% file: main_en.tex
\documentclass{article}
\usepackage{ijcai27}

\usepackage{times}
\usepackage{soul}
\usepackage{url}
\usepackage[hidelinks]{hyperref}
\usepackage[utf8]{inputenc}
\usepackage[small]{caption}
\usepackage{graphicx}
\usepackage{amsmath}
\usepackage{amssymb}
\usepackage{amsthm}
\usepackage{booktabs}
\usepackage{multirow}
\usepackage[switch]{lineno}

\newcommand{\Sbar}{\bar{S}}

\newcommand{\pp}{\,pp}
\title{Successful, but Lucky:\\Policy-Free Physical Health Checks and Repair for Robot Demonstrations}
\author{
Jie Zhang$^{1,2}$\\
\affiliations
{\small $^1$Changchun Institute of Optics, Fine Mechanics and Physics, Chinese Academy of Sciences, Changchun, China}\\
{\small $^2$University of Chinese Academy of Sciences, Beijing, China}\\
\emails
zhangjie26@mails.ucas.ac.cn
}
\graphicspath{{figs/}}
\input{auditrows}\input{repairrows}
\begin{document}
\makeatletter
\twocolumn[{\@maketitle\vspace{-18pt}%
\begin{center}
  \includegraphics[width=\textwidth]{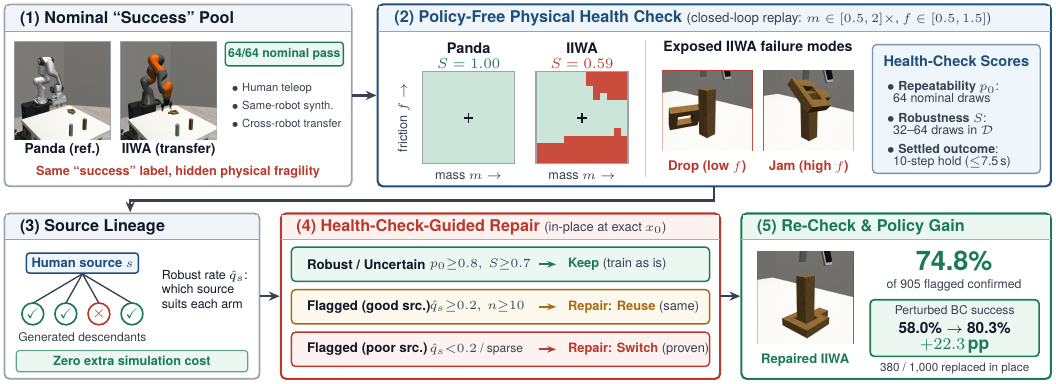}
  \vspace{-6pt}
  \captionof{figure}{End-to-end physical health-check and repair pipeline before policy training. \textbf{(1)}~Human, same-robot, and cross-robot trajectories share one ``success'' label. \textbf{(2)}~Closed-loop replay over mass$\times$friction scores $(p_0,S)$, exposing drops and jams. \textbf{(3)}~Per-source outcomes yield robust rates $\hat q_s$ at zero extra cost. \textbf{(4)}~Repair keeps robust/uncertain data and regenerates flagged ones via reuse or switch. \textbf{(5)}~Re-checking confirms 74.8\% of 905 flagged demos, lifting behavior-cloning (BC) perturbed success from 58.0\% to 80.3\% ($+22.3$ percentage points, pp).}
  \label{fig:overview}
\end{center}\vspace{-4pt}}]
\makeatother

\begin{abstract}
Imitation-learning datasets record whether a demonstration succeeded, not whether that success holds if the object becomes slightly heavier or contact more slippery. Because such physical deviations are routine in manipulation, fragile training data weaken downstream policies under physical shifts. We show that fragile successes are widespread and harmful, and present an end-to-end, policy-free physical health-check and repair framework for robot demonstrations. First, our health check stress-tests recorded end-effector targets in closed loop under randomized mass and friction, measuring nominal repeatability $p_0$ and physical robustness $S$ to separate robust demonstrations from flagged ones. Second, checking 500 human and 800 generated demonstrations across two insertion tasks and four arms exposes fragile successes in every source; source-paired comparisons show same-robot synthesis preserves margin, whereas cross-robot transfer lowers mean $S$ by 0.17--0.33 in four of six settings. Third, health checks build at zero extra cost a transfer record of which human sources suit each robot. Using this lineage to reuse or switch sources recovers independently confirmed robust replacements for 677 of 905 flagged demonstrations (74.8\%). On Square--IIWA, in-place repair of 380/1,000 demos preserves all placements and lifts behavior-cloning (BC) perturbed success from 58.0\% to 80.3\% ($+22.3$\pp, 5 seeds); a 10-seed no-recheck ablation at identical placements and source share reaches 70.2\% vs.\ 79.7\% with re-checking ($+9.5$\pp, $p<0.001$). At 531 demos, repair beats filtering by $+9.6$\pp{} and generalizes to un-audited shifts.
\end{abstract}

\section{Introduction}

A human operator completes an insertion, a data generator synthesizes a new trajectory for the same robot, and cross-embodiment transfer adapts that motion to a different arm. In a standard dataset, all three receive the exact same label: \emph{success}. Once the object becomes slightly heavier or contact friction shifts slightly, however, some of those trajectories still succeed while others fail immediately. On Square assembly, all three motions succeed in all 64 nominal replays with small pose jitter, yet under mass and friction variations their success probabilities diverge to 0.94, 1.00, and 0.59 (Figure~\ref{fig:overview}): the transferred IIWA motion drops the nut at low friction and jams it atop the peg under higher mass and friction.

Slight variations in object weight and contact friction are routine in manipulation, yet most imitation-learning pipelines treat binary success as the sole data-quality criterion: teleoperation datasets keep completed episodes~\cite{mandlekar2021robomimic}, and generators like MimicGen accept trajectories after one nominal check~\cite{mandlekar2023mimicgen,garrett2024skillmimicgen,jiang2025dexmimicgen}. If training data harbor fragile successes, learned policies can inherit that fragility under physical shifts, a link our matched-pair experiments test directly. Existing curation methods estimate policy-learning value~\cite{hejna2025deminf,chen2025demoscore,agia2025cupid,lee2026qoq}, locate critical states~\cite{ciftci2026scrim}, score smoothness~\cite{sojib2026psd}, validate feasibility on the target robot~\cite{yang2026vista}, or draw on target labels~\cite{wang2026cast,zhu2026tuco}. Two complementary questions are how well each success withstands changes in object physics, and how that can guide repair.

We address both with an end-to-end physical health-check and repair framework (Figure~\ref{fig:overview}). First, our \emph{policy-free physical health check} stress-tests each trajectory before policy training: closed-loop replay of recorded end-effector targets under randomized mass and friction separates repeatability ($p_0$) from robustness ($S$), categorizing demonstrations as robust, uncertain, or flagged (Figure~\ref{fig:overview}). Unlike domain randomization during policy training or evaluation, the health check samples many physical settings per motion to score data directly. Second, applying it to synthetic datasets yields a \emph{key diagnostic insight}: because generators derive many trajectories from each human source, per-trajectory checking builds at zero extra cost a transfer record per source and robot. Rather than discarding flagged data, this lineage guides \emph{health-check-guided repair} via source reuse or switching.

We validate the health check, locate where physical margin is lost, and show that repair substantially strengthens downstream policies. Our contributions are:
\begin{enumerate}\setlength{\itemsep}{1pt}\setlength{\parskip}{0pt}\setlength{\topsep}{2pt}
\item \textbf{A policy-free physical health check for demonstrations.} Our audit protocol separates replay error, nominal instability, and physical fragility before training. The score $S$ is repeatable, agrees with blinded human judgments on 79 of 80 videos, drops well before nominal failure as clearance shrinks, and predicts unseen perturbations better than a constant score.
\item \textbf{Diagnosis that fragile data are widespread and driven by cross-robot transfer.} Auditing 1,300 human and generated demonstrations exposes fragile successes in every source and tracks operator skill ($\rho=0.72$). Source-paired comparisons show same-robot synthesis preserves robustness, whereas 49 of 57 cross-robot contrasts fall below Panda, losing 0.17--0.33 in mean $S$ in four of six transfers with arm-specific failures.
\item \textbf{Lineage-guided repair that boosts downstream policy reliability.} Higher-$S$ demonstrations train stronger policies even with source and placement fixed ($+5.3$\pp{} on Square; significant under both un-audited shifts on Threading). Source track records reverse the optimal repair action by source quality on Square, cut compute 7.8$\times$ on poor sources, and recover confirmed robust replacements for 74.8\% of flagged demonstrations. On Square--IIWA, repair lifts perturbed policy success by $+9.6$\pp{} over filtering at 531 demos and by $+22.3$\pp{} (58.0\% to 80.3\%, 5 seeds) via full-dataset in-place repair; in a 10-seed source-matched ablation (64.6\% eligible), per-candidate re-checking adds $+9.5$\pp{} over first-accepted replacements (79.7\% vs.\ 70.2\%, $p<0.001$).
\end{enumerate}

\section{Related Work}

\paragraph{Demonstration generation and physical validity.}
MimicGen~\cite{mandlekar2023mimicgen} and successors~\cite{garrett2024skillmimicgen,jiang2025dexmimicgen} adapt human segments to new scenes and robots, while RoboCasa, RoboTwin~2.0, and DemoGen synthesize diverse scenes~\cite{nasiriany2024robocasa,chen2025robotwin2,xue2025demogen}, accepting trajectories after one check. Physics-aware generators sample feasible motions, PGDG collects disturbance recoveries~\cite{yang2025physicsgen,dai2026pgdg}, RoboCurate replays video data~\cite{kim2026robocurate}, RESET checks reconstructed worlds~\cite{sun2026reset}, and VISTA replays handheld-gripper trajectories on the target robot to score continuity, self-collision, and tracking~\cite{yang2026vista}. Our health check complements them by scoring margin under varied object physics and guiding regeneration.

\paragraph{Data quality and curation for imitation learning.}
Curation ranks data by action divergence and diversity~\cite{belkhale2023dataquality}, operator factors~\cite{maniformer2026hidden}, mutual information~\cite{hejna2025deminf}, rollout classifiers~\cite{chen2025demoscore}, closed-loop influence~\cite{agia2025cupid,lee2026qoq}, state criticality around a trained policy~\cite{ciftci2026scrim}, datamodels~\cite{dass2025datamil}, or smoothness~\cite{sojib2026psd}. CAST and TUCO select data via target labels or rollouts~\cite{wang2026cast,zhu2026tuco}, and Agentic Data Curation edits generators from failures~\cite{zhu2026agentic}. By contrast, we measure execution robustness directly over $\mathcal{D}$ without policies or target labels.

\paragraph{Robustness evaluation under uncertainty.}
Robust grasp metrics score grasps under pose and friction shifts~\cite{mahler2017dexnet2}, while domain and dynamics randomization train across varied physics~\cite{tobin2017domain,peng2018dynamics}. Benchmarks and failure-discovery tools probe trained policies~\cite{pumacay2024colosseum,kim2026robogate}, and physics safety filters vet actions~\cite{johansson2025safety}. We extend grasp stress-testing to full trajectories upstream on data, reporting CIs with multiple-comparison corrections~\cite{agarwal2021precipice,jiang2026benchmarking}.

\begin{figure*}[t]
\centering
\includegraphics[width=0.96\textwidth]{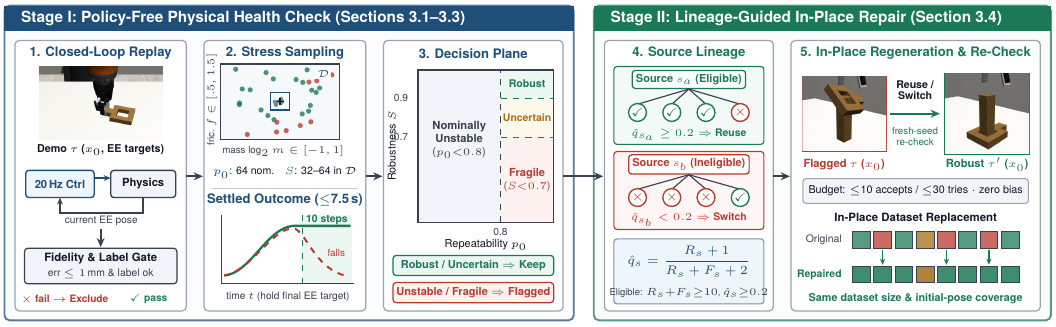}
\vspace{-6pt}
\caption{End-to-end physical health-check and in-place repair pipeline. Stage~I (Sections~\ref{sec:setting}--\ref{sec:score}) runs 20\,Hz closed-loop end-effector (EE) replay with a 1\,mm fidelity gate, samples physics $\mathcal{D}$ under 10-step settled outcomes, and classifies each trajectory in $(p_0,S)$. Stage~II (Section~\ref{sec:repair}) aggregates zero-cost source lineage $\hat q_s$ to reuse eligible sources or switch from poor ones, re-checks replacements with fresh seeds, and substitutes flagged data in place.}
\label{fig:method}
\vspace{-7pt}
\end{figure*}

\section{Physical Health Check and Repair}
\label{sec:method}
Our framework has two stages (Figures~\ref{fig:overview} and~\ref{fig:method}): a policy-free health check that stress-tests and classifies demonstrations (Sections~\ref{sec:setting}--\ref{sec:score}), and a lineage-guided rule that repairs flagged data in place (Section~\ref{sec:repair}).

\subsection{Problem Setting}
\label{sec:setting}
A demonstration $\tau$ specifies an initial simulator state, recorded robot states and commands, the simulation model, and a binary task predicate. Given a declared distribution $\mathcal{D}$ over physical parameters $\xi$ (mass and friction), we estimate how often $\tau$'s motion succeeds under $\xi\sim\mathcal{D}$. As with robust grasp metrics~\cite{mahler2017dexnet2}, the audit is policy-free and reports success conditional on the robot, controller, predicate, and $\mathcal{D}$.

\subsection{Replaying a Demonstrated Motion}
\label{sec:replay}
Open-loop playback drifts as soon as contact forces change. Instead, we reconstruct each step's desired end-effector pose from the recorded pose and command under the original controller, then track these targets in closed loop at 20\,Hz from the arm's current pose while replaying the recorded gripper command. The arm follows the demonstrated path while the object responds freely to contact, letting early slips cascade.

\paragraph{Fidelity and label checks.}
We require nominal replay to keep median end-effector error and maximum pre-contact object error within 1\,mm; failing trajectories are excluded. A separate open-loop replay re-verifies the recorded success label.

\paragraph{Terminal success.}
Insertion outcomes can change after the arm stops: a perched nut may fall, or a tilted nut may slide home. We hold the final target and gripper command and declare success only if the predicate holds for ten consecutive settled steps (by 7.5\,s at latest; Figure~\ref{fig:method}). Square uses the benchmark predicate; Threading tests geometric passage of the needle through the ring.

\subsection{Robustness Score and Decision Classes}
\label{sec:score}
Let $Y_\tau(\xi,\epsilon)\in\{0,1\}$ denote settled terminal success under physics $\xi=(m,f)$ and small initial-pose jitter $\epsilon$. We estimate
\begin{equation}\vspace{-3pt}
p_0(\tau)=\mathbb{E}_\epsilon\left[Y_\tau(\xi_0,\epsilon)\right],\quad
S(\tau)=\mathbb{E}_{\xi\sim\mathcal{D},\,\epsilon}\left[Y_\tau(\xi,\epsilon)\right],
\end{equation}
where $\xi_0$ is nominal physics. Intuitively, $p_0$ captures \emph{local repeatability} and $S$ captures \emph{physical robustness} over $\mathcal{D}$. Jitter $\epsilon$ is uniform within $\pm 0.1$\,mm per axis and $\pm 0.1^\circ$ in yaw. Under $\mathcal{D}$, we sample $\log_2 m\sim\mathcal{U}[-1,1]$ (scaling object mass and inertia by $m$) and $f\sim\mathcal{U}[0.5,1.5]$ independently, scaling sliding friction on all geometries by $f$ so shifts act even where gripper pads dominate contact friction.

We estimate $p_0$ from 64 replays and $S$ from 32, adding 32 more whenever the initial estimate falls within 0.15 of the 0.8 threshold. Among trajectories passing fidelity and label checks, we assign each to one of four classes (Figure~\ref{fig:method}): \emph{nominally unstable} ($p_0<0.8$, unreliable even nominally); and among nominally stable trajectories, \emph{fragile success} ($S<0.7$, breaks under physical shifts), \emph{uncertain} ($S\in[0.7,0.9]$, a noise buffer), and \emph{robust} ($S>0.9$). Classes drive filtering and repair; all quantitative comparisons use continuous scores.

\paragraph{Failure directions.}
To see \emph{where} a motion fails, we fit an $\ell_2$-regularized logistic model $\operatorname{logit}\Pr(Y_\tau=1\mid m,f)=b_0+b_m\log_2 m+b_f(f-1)$ to each trajectory with $0.1\leq S\leq0.9$. The larger standardized coefficient gives the dominant sensitivity (e.g., low vs.\ high friction).

\begin{figure*}[t]
\centering
\includegraphics[width=\textwidth]{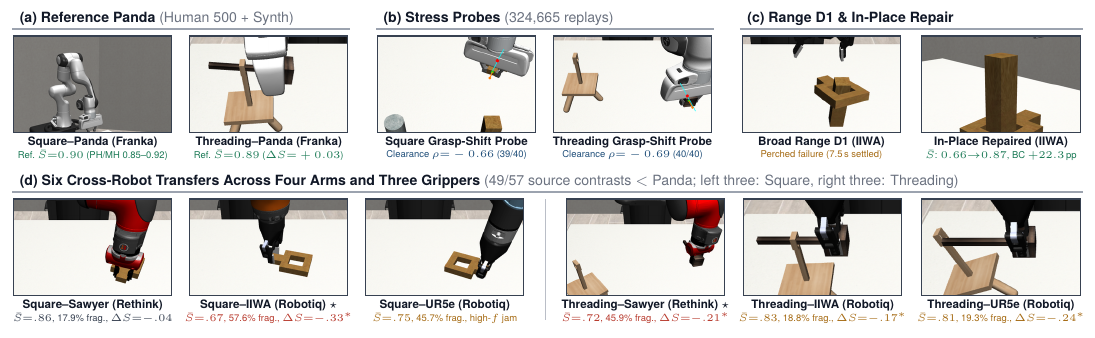}
\vspace{-6pt}
\caption{Qualitative overview of the twelve evaluation settings across four arms and three grippers. \textbf{(a)}~Panda human (500) and same-robot synthetic data. \textbf{(b)}~Clearance and grasp-shift probes (324,665 replays). \textbf{(c)}~Broad-range D1 perched failure (Supplement) vs.\ repaired Square--IIWA ($+22.3$\pp). \textbf{(d)}~Six cross-robot transfers on Square (left) and Threading (right) showing $\bar S$, fragile share, and paired $\Delta S$ ($*$: Holm-significant; $\star$: repair targets).}
\label{fig:gallery}
\vspace{-6pt}
\end{figure*}

\subsection{Audit-Guided Repair}
\label{sec:repair}
Auditing flags fragile trajectories, yet merely discarding them shrinks dataset size and hard-placement coverage. With the generator and human sources available, source lineage enables targeted in-place repair in three steps. First, for each source $s$ on a target robot and task, we score its audit history via the Laplace-smoothed robust fraction
\begin{equation}\vspace{-3pt}
\hat q_s=\frac{R_s+1}{R_s+F_s+2},
\end{equation}
where $R_s$ and $F_s$ count robust and fragile descendants; source $s$ is \emph{eligible} if $R_s+F_s\geq10$ and $\hat q_s\geq0.2$ (Figure~\ref{fig:method}). Second, any fragile, nominally unstable, or label-failed demonstration is \emph{flagged} and regenerated from its exact initial state: if its source is eligible (a reliable source that slipped once), we \emph{reuse} it; otherwise (a source that rarely transfers well), we \emph{switch} to the generator's default choice among eligible sources. Third, the generator resamples segment boundaries and action noise, and we audit each accepted candidate until finding a robust replacement, reaching 10 acceptances, or exhausting 30 attempts. Every replacement is independently re-audited with fresh seeds to remove selection bias. On an existing dataset, each recovered replacement substitutes its flagged original in place while unresolved episodes remain intact, preserving dataset size and coverage.

\section{Experimental Setup}
\label{sec:setup}

\paragraph{Tasks and data.}
We study two robosuite~1.4.1 / MuJoCo~2.3.2 insertion tasks across four arms (Figure~\ref{fig:gallery})~\cite{zhu2020robosuite,todorov2012mujoco}: Square (nut onto peg) and Threading (needle through ring), denoting task--robot pairs as e.g.\ Square--IIWA. We audit all 500 robomimic Square human demonstrations~\cite{mandlekar2021robomimic} (200 proficient PH; 300 multi-operator MH, six operators) and official MimicGen datasets~\cite{mandlekar2023mimicgen} adapted from 10 Panda sources per task to Panda, Sawyer, IIWA, and UR5e: 100 standard-range demonstrations per arm/task (800 total), plus all 1,000 demonstrations in the two most fragile settings (Square--IIWA, Threading--Sawyer) for repair and policy experiments.

\paragraph{Source attribution and paired comparisons.}
Because robots accept different mixes of human sources, raw averages confound robot effects with source composition; we therefore compare conditions \emph{within} each shared human source. Since released MimicGen files omit source IDs, we match each trajectory to the source with closest pre-grasp end-effector targets in object coordinates (99.6\% accuracy on Square, 722/725; 98.8\% on Threading, 681/689). Within each source ($\ge 5$ scorable descendants per condition, supplementing sparse sources), we average $S$, take per-source differences, and average equally across sources, reporting source-bootstrap 95\% CIs and exact sign-flip tests with Holm correction~\cite{holm1979simple} separately for the two same-robot and six cross-robot contrasts.

\paragraph{Policy learning and evaluation.}
We train state-based (low-dim observation) robomimic BC-RNN policies (two-layer 400-unit LSTM, five-component Gaussian mixture head) for 2,000 epochs~\cite{mandlekar2021robomimic}, selecting the middle of the top three consecutive checkpoints by nominal success. Each seed runs 200 episodes per condition with shared initial states and perturbations under the benchmark predicate. Beyond nominal physics and fresh draws from $\mathcal{D}$ (our primary metric, hereafter \emph{perturbed success}), we test two un-audited shifts: a four-step horizontal impulse after lift and a 20\,mm CoM shift. Seeds are the statistical unit, using Welch intervals and exact permutation tests with Holm correction per family. Under a prespecified two-stage rule, positive but inconclusive five-seed subset contrasts extend to ten seeds with 97\% CIs. Fixed-budget contrasts are tested on Square and descriptive on Threading.

\paragraph{In-place repair of the full dataset.}
On Square--IIWA, we compare all 1,000 originals against in-place repair substituting recovered flagged episodes at exact initial poses (5-seed Welch 95\% CI and exact permutation test). To isolate per-candidate re-checking, we add a 10-seed \emph{no-recheck} control replacing the exact same 380 demos under the same source rule (64.6\% eligible share) with the first nominally accepted candidate, versus 10-seed audit-repaired policies (seeds 701--710).

\section{Results}
\label{sec:results}
We ask three questions: is the health check a reliable measurement (Section~\ref{sec:val})? What drives margin loss across human and synthetic cohorts (Sections~\ref{sec:prevalence}--\ref{sec:transfer})? And does in-place repair fix flagged demonstrations and strengthen policies (Sections~\ref{sec:rule}--\ref{sec:policy})?

\begin{table*}[t]
\centering
\small\renewcommand{\arraystretch}{0.92}
\newcommand{\PH}{Human PH}
\newcommand{\MH}{Human MH}
\newcommand{\basecell}{reference}
\begin{tabular*}{\textwidth}{@{\extracolsep{\fill}}llrrrrrlr@{}}
\toprule
Task & Source / robot & $N$ & Excluded & Uncertain & $\Sbar$ & Fragile / classified & Paired $\Delta S$ vs.\ Panda [95\% CI] & Holm $p$\\
\midrule
\auditrows
\bottomrule
\end{tabular*}
\caption{Audit of human (Panda) and generated demonstrations (standard range). $\Sbar$: scorable mean; \emph{Fragile/classified}: among robust or fragile trajectories; paired $\Delta S$: arm vs.\ Panda within source (bold: Holm-significant).}
\label{tab:audit}
\vspace{-5pt}
\end{table*}

\begin{figure*}[t]
\centering
\includegraphics[width=\textwidth]{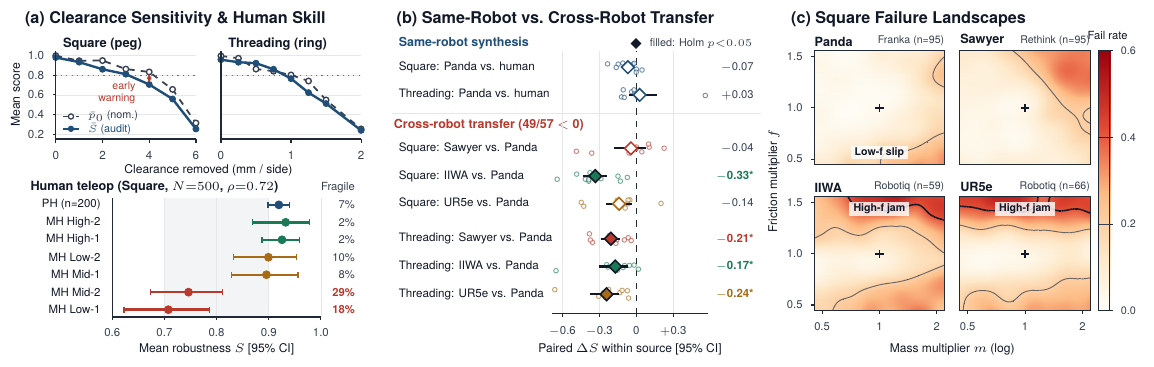}
\vspace{-6pt}
\caption{Physical health checks validate early-warning sensitivity and isolate cross-robot transfer as the driver of margin loss. \textbf{(a)}~Top: shrinking clearance lowers $\bar S$ before $\bar p_0{<}0.8$; bottom: Square human data ($N{=}500$) track skill ($\rho{=}0.72$). \textbf{(b)}~Paired $\Delta S$: same-robot synthesis stays intact, while 49/57 cross-robot contrasts fall below Panda. \textbf{(c)}~Square failure maps: Panda fails at low $f$, IIWA/UR5e at high $f$.}
\label{fig:audit}
\vspace{-6pt}
\end{figure*}

\subsection{Is the Audit a Reliable Measurement?}
\label{sec:val}
We verify repeatability, human-judgment agreement, clearance sensitivity, and out-of-sample prediction.

\paragraph{Repeatability.}
Fresh-seed re-audits yielded zero flips between robust and fragile across all 264 clearly classified repeat pairs; the remaining 117 pairs had at least one score in the uncertain band, confirming it absorbs sampling noise.

\paragraph{Terminal outcomes.}
A blinded human evaluator labeled 40 boundary-enriched replay videos per task; our settled terminal criterion agreed on 79 of 80 videos (39/40 Square, 40/40 Threading).

\paragraph{Response to a controlled change.}
Shrinking insertion clearance on 20 robust demonstrations per task (widening the peg or thickening the ring) while holding the motion fixed steadily reduced $S$ (Spearman $\rho=-0.66$ on Square; $-0.69$ on Threading; Figure~\ref{fig:audit}a, top). Notably, $S$ acted as an early warning well before nominal execution broke down: removing 4\,mm per side on Square cut mean $S$ by 0.275 (95\% CI $[0.142,0.413]$) while $p_0$ stayed at 0.834; removing 1\,mm on Threading cut $S$ by 0.194 $[0.097,0.298]$ with $p_0=0.803$.

\paragraph{Prediction of unseen perturbations.}
Per-trajectory logistic models predicted success on 32 fresh draws better than the constant score $S$, achieving Brier skill scores of 0.38 $[0.32,0.43]$ on 144 Square trajectories and 0.30 $[0.25,0.35]$ on 151 Threading trajectories, showing that the audit captures \emph{where} a motion fails as well as how often.

\subsection{Fragile Successes Appear in Every Data Source}
\label{sec:prevalence}
Applying the validated audit across human and synthetic cohorts (Table~\ref{tab:audit}) exposes fragile successes in every source. Human teleoperation contains 47 fragile episodes out of 500, and robustness tracks operator skill (Figure~\ref{fig:audit}a, bottom): in MH, mean $S$ rises from 0.803 (least proficient) to 0.822 and 0.929 (most proficient), correlating strongly across six operators ($\rho=0.72$, fragile shares up to 28.6\%). Generated data span an even wider range: on Panda, under one-fifth of classified demonstrations are fragile, whereas on Square--IIWA, 19 of 33 classified demonstrations (57.6\%) are fragile alongside 16 exclusions, 25 nominally unstable motions, and 26 uncertain scores, confirming binary success is a weak guarantee.

\subsection{Changing the Robot Removes Physical Margin}
\label{sec:transfer}
Tracking each human source along the generation chain isolates where margin is lost (Figure~\ref{fig:audit}b): \emph{changing the robot, rather than synthesis itself, erodes physical margin}. Same-robot synthesis on Panda preserves robustness, shifting mean $S$ by $-0.068$ on Square and $+0.028$ on Threading relative to human sources (Holm $p=0.094$, $0.947$). In contrast, 49 of 57 cross-robot source comparisons fall below Panda descendants of the same source, and four of six aggregate transfers drop significantly by 0.170--0.331: Square--IIWA drops most ($-0.331$, 95\% CI $[-0.435,-0.234]$), Square--Sawyer stays close to Panda ($-0.043$), and all three Threading transfers lose margin.

\begin{figure*}[t]
\centering
\includegraphics[width=0.96\textwidth]{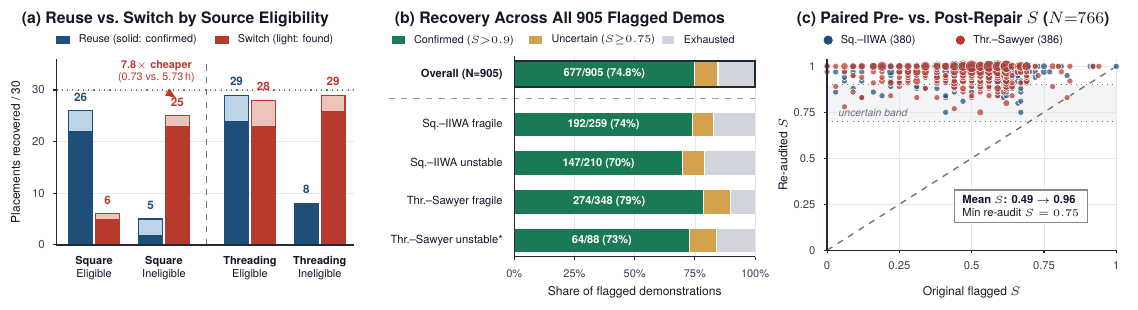}
\vspace{-7pt}
\caption{Source lineage selects the optimal repair action and recovers most flagged demonstrations. \textbf{(a)}~Head-to-head tests ($n{=}30$/group) show eligibility reverses the best Square action (26/30 vs.\ 6/30; 5/30 vs.\ 25/30) and cuts compute $7.8\times$. \textbf{(b)}~Recovery across 905 flagged demonstrations (*two label failures) confirms 74.8\% robust replacements. \textbf{(c)}~Paired pre- vs.\ post-repair $S$ ($N{=}766$) rises from 0.49 to 0.96 (min $0.75$).}
\label{fig:repair}
\vspace{-7pt}
\end{figure*}

Different robots also fail in opposite physical regimes (Figure~\ref{fig:audit}c). Among Square transition-range motions, low friction dominates on Panda (14/29), whereas high friction dominates on IIWA (30/67) and UR5e (25/56), both with Robotiq grippers. Tweaking a single friction constant could not reproduce this shift without degrading nominal reliability: halving Panda's finger friction narrowed its gap to IIWA largely by cutting Panda's nominally stable rate from 0.96 to 0.74. Cross-embodiment margin loss thus arises from coupled contact dynamics rather than single-parameter miscalibration, underscoring the need for end-to-end physical auditing.

\subsection{Source Track Records Decide How to Repair}
\label{sec:rule}
Cross-robot transfer produces abundant fragile motions whose robustness varies sharply across human sources. Intuitively, if a generally reliable source slips on one placement, retrying it should succeed; if a source rarely transfers reliably, switching to a proven source should save substantial search. Across both 1,000-episode pools, auditing flags 469 Square--IIWA and 436 Threading--Sawyer demonstrations (905 total: 607 fragile, 296 nominally unstable, 2 label failures), with 2/10 Square and 7/10 Threading sources eligible. Per task, we sampled 30 flagged episodes from eligible sources and 30 from ineligible ones, running reuse and switch from identical initial states.

\begin{table}[t]
\centering\small
\newcommand{\eligible}{Yes}
\newcommand{\other}{No}
\begin{tabular*}{\columnwidth}{@{\extracolsep{\fill}}llrrrr@{}}
\toprule
& Source & \multicolumn{2}{c}{Robust found} & \multicolumn{2}{c}{Confirmed}\\
\cmidrule(lr){3-4}\cmidrule(lr){5-6}
Task & eligible & Reuse & Switch & Reuse & Switch\\
\midrule
\repairrows
\bottomrule
\end{tabular*}
\caption{Reuse vs.\ switch on 30 placements/row (\emph{Confirmed}: robust on independent re-audit; bold: better).}
\label{tab:repair}
\vspace{-5pt}
\end{table}

Table~\ref{tab:repair} and Figure~\ref{fig:repair}a confirm that source history decisively anticipates the right action. On Square, the preferred operation \emph{reverses completely}: reuse finds robust replacements on 26/30 vs.\ 6/30 placements for eligible sources, whereas switching succeeds on 25/30 vs.\ 5/30 for ineligible ones. On Threading, both work well on eligible sources, while switching dominates on ineligible ones (29/30 vs.\ 8/30). Even conditioned on generator acceptance, switching raises the robust share of accepted candidates on ineligible sources by $+17.5$\pp{} on Square and $+26.0$\pp{} on Threading (paired bootstrap 95\% CIs $[10.8,27.0]$, $[18.6,36.9]$). Choosing wrongly is costly: on ineligible Square sources, reuse burns 5.73 CPU core-hours/replacement vs.\ 0.73 for switching ($7.8\times$).

\subsection{Repair Recovers Most Flagged Demonstrations}
\label{sec:recovery}
Applying this rule across all 905 flagged demonstrations recovers 766 replacements, nearly tripling the 257 robust trajectories from accepting the first candidate. Under fresh-seed re-auditing, 677 remain strictly robust (Figure~\ref{fig:repair}b; 74.8\% overall; 76.8\%, 466/607, for fragile successes), while the other 89 stay uncertain ($S\ge0.75$), lifting mean $S$ at identical placements from 0.49 to 0.96 (Figure~\ref{fig:repair}c). Of 139 unrecovered placements, 97 hit the 30-attempt cap before 10 acceptances, indicating limited candidate supply rather than unsolvable geometry ($\sim$413 CPU core-hours, $\sim$0.5/replacement).

\begin{figure*}[t]
\centering
\includegraphics[width=0.96\textwidth]{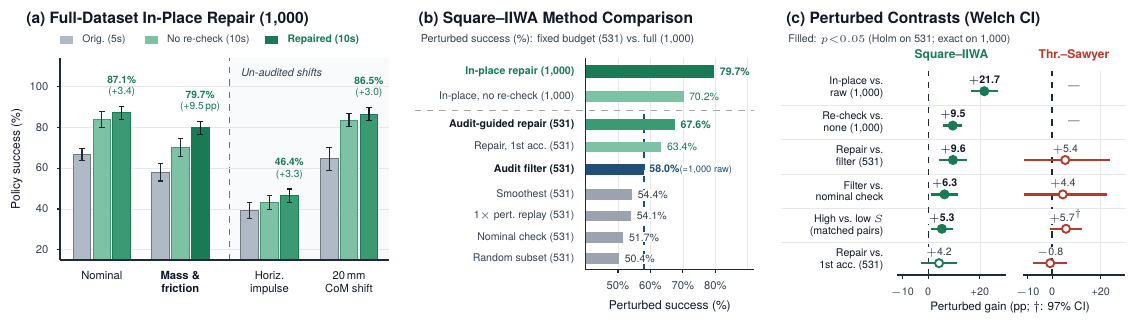}
\vspace{-7pt}
\caption{Audited and repaired datasets improve downstream BC policies. \textbf{(a)}~Full Square--IIWA in-place repair (1,000 demos, mean $\pm$ SD): original (5s), no re-check (10s), and repaired (10s; gains vs.\ no re-check). \textbf{(b)}~Square--IIWA comparison: filter matches 1,000 raw (58.0\%); in-place repair hits 70.2\% without and 79.7\% with re-checking (10s; 80.3\% on 5s). \textbf{(c)}~Perturbed Welch 95\% CIs ($\dagger$: 97\%; filled: $p{<}0.05$).}
\label{fig:policy}
\vspace{-6pt}
\end{figure*}

\subsection{Downstream Policies Benefit from Audited Data}
\label{sec:policy}
We evaluate policy gains in three steps: (1) full-dataset in-place repair, (2) fixed-budget method comparisons, and (3) matched pairs isolating higher $S$.

\begin{table}[t]
\centering\scriptsize\renewcommand{\arraystretch}{0.94}
\setlength{\tabcolsep}{2.0pt}
\begin{tabular*}{\columnwidth}{@{\extracolsep{\fill}}lrrrr@{}}
\toprule
Condition & Orig.\ (5s) & No re-chk (10s) & Rep.\ (10s) & $\Delta$\\
\midrule
Nominal & $66.5\pm2.9$ & $83.7\pm3.9$ & $87.1\pm3.2$ & $+3.4$\\
\textbf{Mass \& fric.} & $\mathbf{58.0\pm4.3}$ & $\mathbf{70.2\pm4.5}$ & $\mathbf{79.7\pm3.1}$ & $\mathbf{+9.5}$\\
Impulse & $39.3\pm3.8$ & $43.0\pm3.4$ & $46.4\pm3.4$ & $+3.3$\\
CoM shift & $64.6\pm5.7$ & $83.5\pm3.1$ & $86.5\pm3.2$ & $+3.0$\\
\midrule
Drop (Nom.$-$Pert.) & $8.5$ & $13.5$ & $7.4$ & $-6.1$\\
\bottomrule
\end{tabular*}
\caption{Full Square--IIWA in-place repair (1,000 placements, mean $\pm$ SD \%, 200 episodes; bold: primary; $\Delta$: Rep.\ $-$ No re-chk). \emph{No re-chk} replaces the same 380 demos under the same source rule (64.6\% eligible) with the first accepted candidate. On seeds 701--705 (5s), repaired perturbed success is $80.3\pm3.3\%$ ($+22.3$\pp{} vs.\ Orig.; $+10.1$\pp{} vs.\ 5s No re-chk).}
\label{tab:inplace}
\vspace{-5pt}
\end{table}

\paragraph{1. In-place repair of the full dataset (+22.3\,pp; re-check +9.5\,pp).}
Of 1,000 Square--IIWA demos, auditing flags 469 and recovers 380 replacements (339 strictly robust; 41 at $S\ge0.75$), lifting $\Sbar$ across 831 scorable demos from 0.662 to 0.873 (fragile: 259 to 45; unstable: 210 to 44). On the prespecified 5 seeds, perturbed success rises from 58.0\% to 80.3\% ($+22.3$\pp, $[16.7,27.9]$, $p=0.0079$; nominal $+21.5$\pp; impulse $+8.9$\pp; CoM $+23.0$\pp).

In the 10-seed \emph{no-recheck} control (same 380 placements and 64.6\% eligible share; 124/380 match, 256 differ with $\Sbar=0.640$ vs.\ $0.965$; 166 fragile, $\Sbar=0.773$ across 830 scorable), perturbed success reaches 70.2\% ($+12.2$\pp{} vs.\ original, $[6.7,17.6]$, $p<0.001$; nominal 83.7\%, a 13.5\pp{} drop; Table~\ref{tab:inplace}, Figure~\ref{fig:policy}a). Per-candidate re-checking reaches 79.7\% ($+21.7$\pp{} overall, $[16.5,26.9]$), adding $+9.5$\pp{} ($[5.9,13.2]$, $p<0.001$; 9/10 seeds; paired $+9.5$\pp, $p=0.004$; last checkpoint $+10.7$\pp, $p<0.001$), plus $+3.4$\pp{} nominally ($p=0.049$) and $+3.3$/$+3.0$\pp{} on impulse/CoM ($p=0.050$/$0.051$). Both arms rely on the initial audit to flag the 380 demos and select sources, keeping the 89 unresolved demos intact to match source share.

\begin{table}[t]
\centering\footnotesize\renewcommand{\arraystretch}{0.92}
\setlength{\tabcolsep}{2.2pt}
\begin{tabular*}{\columnwidth}{@{\extracolsep{\fill}}lrrrr@{}}
\toprule
& \multicolumn{2}{c}{Square--IIWA} & \multicolumn{2}{c}{Threading--Sawyer}\\
\cmidrule(lr){2-3}\cmidrule(lr){4-5}
Training data & Nom. & Pert. ($\Delta$) & Nom. & Pert.\\
\midrule
\multicolumn{5}{l}{\emph{Standard / cheap filtering baselines}}\\
\hspace{0.5em}Random subset          & 56.6 & 50.4 (---) & 77.9 & 69.7\\
\hspace{0.5em}Nominal check          & 60.7 & 51.7 ($+$1.3) & 75.3 & 65.7\\
\hspace{0.5em}One perturbed replay   & 62.5 & 54.1 ($+$3.7) & 80.2 & 69.6\\
\hspace{0.5em}Smoothest motions      & 64.6 & 54.4 ($+$4.0) & \textbf{82.2} & 71.0\\
\midrule
\multicolumn{5}{l}{\emph{Our audit: filter only (drop flagged)}}\\
\hspace{0.5em}Audit filter           & 70.1 & 58.0 ($+$7.6) & 76.8 & 70.1\\
\midrule
\multicolumn{5}{l}{\emph{Our audit: lineage-guided repair}}\\
\hspace{0.5em}Repair, first accepted & 73.9 & 63.4 ($+$13.0) & 81.8 & \textbf{76.3}\\
\hspace{0.5em}\textbf{Audit-guided repair} & \textbf{77.2} & \textbf{67.6 ($+$17.2)} & 78.8 & 75.5\\
\bottomrule
\end{tabular*}
\caption{Fixed-budget comparison (531 Square, 564 Threading; 5s \%; $\Delta$: Square perturbed vs.\ random). Filter matches 1,000 raw (58.0\%); repair hits 67.6\% (531) and 79.7\%/80.3\% (1,000, 10s/5s, Table~\ref{tab:inplace}).}
\label{tab:policy}
\vspace{-5pt}
\end{table}

\paragraph{2. Head-to-head comparison at a fixed budget.}
Fixing the budget to the unflagged pool (531 Square, 564 Threading), we compare cheap baselines, our \emph{audit filter}, and \emph{audit-guided repair} (531 drawn from 380 replacements plus 531 unflagged, plus a first-accepted ablation; Table~\ref{tab:policy}). On Square (Figure~\ref{fig:policy}b--c), cheap filters gain modestly (51.7--54.4\% vs.\ 50.4\% random). Our audit filter reaches 58.0\%, beating nominal checking ($+6.3$\pp, $[1.2,11.4]$, Holm $p=0.048$) and \emph{matching 1,000 raw demos with half the data}. \emph{Audit-guided repair adds $+9.6$\pp{} over filtering} to 67.6\% ($[4.1,15.1]$, Holm $p=0.016$; $+17.2$\pp{} over random; vs.\ 63.4\% first-accepted, $+4.2$\pp, $p=0.20$), also lifting impulse ($+4.1$\pp{} $[0.8,7.4]$) and CoM ($+11.7$\pp{} $[7.1,16.3]$); restoring all 1,000 placements hits 79.7\% (10s; 80.3\% 5s). On Threading, both repair variants lead filtering (75.5\%/76.3\% vs.\ 70.1\%), matching 1,000 originals (75.6\%).

\paragraph{3. Controlled check: higher $S$ itself improves learning.}
Pairing nominally stable demos within each source at nearby poses (272 Square, 405 Threading pairs), high-$S$ policies beat low-$S$ by $+5.3$\pp{} under perturbation on Square (50.1\% vs.\ 44.8\%, $[1.2,9.4]$, Holm $p=0.016$; random halves: $+1.8$\pp) and $+5.7$\pp{} on Threading (97\% CI $[-1.0,12.4]$, Holm $p=0.060$), with significant gains on both un-audited Threading shifts ($+7.0$\pp{} impulse, $p=0.010$; $+6.5$\pp{} CoM, $p<0.001$) and nominal gains of $+8.0$\pp{} and $+6.7$\pp{} ($p\le0.024$).

\section{Discussion}
\label{sec:discussion}

\paragraph{How audit-guided repair drives policy gains.}
Matched pairs confirm lower-$S$ demos weaken policies at fixed source and placement, while in-place repair preserves all 1,000 placements (71 reuse, 309 switch lift Square--IIWA eligible share from 33.7\% to 64.6\%; 48\% to 70\% at fixed budget). Along our 1,000-demo ablation, audit-guided flagging and source switching yield $+12.2$\pp{} (56\% of the $+21.7$\pp{} 10-seed gain), while per-candidate re-checking adds $+9.5$\pp{} (44\%, $p<0.001$) at identical source share and halves the selected-checkpoint drop (13.5\pp{} to 7.4\pp; last checkpoint: $+10.7$\pp{} perturbed, $+7.3$\pp{} nominal). Physical perturbations are also needed to flag bad data: 259 of 469 flagged demos (55.2\%) pass nominal replay ($p_0\ge0.8$) and are exposed only under mass/friction shifts (Supplement).

\paragraph{Scope and future work.}
We focus on MuJoCo insertion with MimicGen-style generation for fragile cross-robot transfers; extending auditing and lineage-guided repair to broader tasks, generators, and real robots via calibrated digital twins or physical replays is future work.

\section{Conclusion}
Binary success shows only that a motion worked once nominally. Closed-loop replay under randomized physics gives a policy-free health check exposing fragile successes, tracing margin loss to cross-robot transfer, and confirming fragile data weaken policies. Source lineage turns checking into in-place repair: on Square--IIWA, repair beats filtering by $+9.6$\pp{} at 531 demos and lifts perturbed success from 58.0\% to 80.3\% (5s; 79.7\% on 10s, $+9.5$\pp{} over no-recheck, $p<0.001$), pointing toward self-checking generators.

\clearpage
\section*{Use of AI}
Under the authors' direct supervision, large language models were used to assist with literature review, LaTeX typesetting and polishing, and drafting of experiment automation scripts. All methodological formulations, statistical analyses, experimental designs, code execution, and the final manuscript were independently checked and verified by the authors, who take full responsibility for the entire content.

\bibliographystyle{named}
\bibliography{references}
\end{document}

%% file: auditrows.tex
\newcommand{\auditrows}{%
Square & \PH & 200 & 5 & 35 & .919 & 13/157 (8.3\%) & --- & --- \\
       & \MH & 300 & 3 & 37 & .851 & 34/230 (14.8\%) & --- & --- \\
\cmidrule(lr){2-9}
       & Panda  &100& 0&18&.902&6/77 (7.8\%)& \basecell & ---\\
       & Sawyer &100& 0&17&.858&14/78 (17.9\%)&$-.043$ {\scriptsize[$-.18$, $.08$]}&.555\\
       & IIWA   &100&16&26&.667&19/33 (57.6\%)&$\mathbf{-.331}$ {\scriptsize[$-.44$, $-.23$]}&\textbf{.012}\\
       & UR5e   &100&18&20&.749&21/46 (45.7\%)&$-.139$ {\scriptsize[$-.25$, $-.03$]}&.070\\
\midrule
Threading & Panda  &100&0&17&.890&12/81 (14.8\%)&\basecell&---\\
          & Sawyer &100&0&29&.719&28/61 (45.9\%)&$\mathbf{-.205}$ {\scriptsize[$-.29$, $-.13$]}&\textbf{.020}\\
          & IIWA   &100&1&15&.829&13/69 (18.8\%)&$\mathbf{-.170}$ {\scriptsize[$-.30$, $-.07$]}&\textbf{.035}\\
          & UR5e   &100&3&22&.812&11/57 (19.3\%)&$\mathbf{-.240}$ {\scriptsize[$-.38$, $-.14$]}&\textbf{.020}\\
}

%% file: repairrows.tex
\newcommand{\repairrows}{%
Square & \eligible &\textbf{26}&6&\textbf{22}&5\\
       & \other &5&\textbf{25}&2&\textbf{23}\\
\midrule
Threading & \eligible &\textbf{29}&28&\textbf{24}&23\\
          & \other &8&\textbf{29}&8&\textbf{26}\\
}